\documentclass[conference]{IEEEtran}
\IEEEoverridecommandlockouts
\usepackage[T1]{fontenc}
\usepackage{cite}

\usepackage{graphicx}
\usepackage{amsmath,amssymb}
\usepackage{booktabs}
\usepackage{xcolor}
\usepackage{tikz}
\usepackage{enumitem}
\setlist{topsep=2pt,partopsep=0pt,parsep=0pt,itemsep=1pt}
\usetikzlibrary{arrows.meta,positioning,calc}
\usepackage[format=plain,labelformat=simple,labelsep=period,font=small,compatibility=false]{caption}
\usepackage[font=footnotesize,skip=3pt,subrefformat=parens]{subcaption}
\usepackage[export]{adjustbox}
\graphicspath{{./figures/}}

\makeatletter
\def\thebibliography#1{\section*{\refname}%
    \addcontentsline{toc}{section}{\refname}%
    \scriptsize\vskip 0.3\baselineskip plus 0.1\baselineskip minus 0.1\baselineskip%
    \list{\@biblabel{\@arabic\c@enumiv}}%
    {\settowidth\labelwidth{\@biblabel{#1}}%
    \leftmargin\labelwidth
    \advance\leftmargin\labelsep\relax
    \itemsep \IEEEbibitemsep\relax
    \usecounter{enumiv}%
    \let\p@enumiv\@empty
    \renewcommand\theenumiv{\@arabic\c@enumiv}}%
    \let\@IEEElatexbibitem\bibitem%
    \def\bibitem{\@IEEEbibitemprefix\@IEEElatexbibitem}%
\def\newblock{\hskip .11em plus .33em minus .07em}%
\ifCLASSOPTIONtechnote\sloppy\clubpenalty4000\widowpenalty4000\interlinepenalty100%
\else\sloppy\clubpenalty4000\widowpenalty4000\interlinepenalty500\fi%
    \sfcode`\.=1000\relax}
\makeatother

\newcommand{\host}{{\upshape\textsc{Host}}}

\definecolor{cvprblue}{rgb}{0.21,0.49,0.74}

\definecolor{nSand}{HTML}{EFE6D2}
\definecolor{nSlate}{HTML}{D9E2E8}
\definecolor{nSlateD}{HTML}{BFCFDA}
\definecolor{nClay}{HTML}{F0D9C6}
\definecolor{nSage}{HTML}{D8E3CF}
\definecolor{nSageD}{HTML}{BCD2AE}
\definecolor{nStone}{HTML}{ECEAE5}
\definecolor{nSlateLine}{HTML}{5F7F96}
\definecolor{nClayLine}{HTML}{B27A55}
\definecolor{nSageLine}{HTML}{6E8F5F}
\definecolor{nSlateBg}{HTML}{F1F4F6}
\definecolor{nClayBg}{HTML}{FAF2EB}
\definecolor{nSageBg}{HTML}{F2F6EE}
\definecolor{nInk}{HTML}{3A3F44}
\usepackage[breaklinks,colorlinks,allcolors=cvprblue]{hyperref}
\usepackage[capitalize]{cleveref}
\crefname{section}{Sec.}{Secs.}
\Crefname{section}{Section}{Sections}
\Crefname{table}{Table}{Tables}
\crefname{table}{Tab.}{Tabs.}

\title{Auditing Attention-Level Oracles with Held-Out and Shuffled Targets}
\author{
\IEEEauthorblockN{Farizeh Aldabbas\IEEEauthorrefmark{1}\IEEEauthorrefmark{2}\IEEEauthorrefmark{3},
Lorenz Sparrenberg\IEEEauthorrefmark{1}\IEEEauthorrefmark{3},
Hossam Elsafty\IEEEauthorrefmark{1}\IEEEauthorrefmark{2}\IEEEauthorrefmark{3},
Rafet Sifa\IEEEauthorrefmark{1}\IEEEauthorrefmark{2}\IEEEauthorrefmark{3}}
\IEEEauthorblockA{
\IEEEauthorrefmark{1}University of Bonn, Bonn, Germany\\
\IEEEauthorrefmark{2}Fraunhofer IAIS, Sankt Augustin, Germany\\
\IEEEauthorrefmark{3}Lamarr Institute, Bonn, Germany}
\thanks{Code: \url{https://github.com/Faalda/host-attention-audit}}
}

\begin{document}
\maketitle

\begin{abstract}
A model that scores well against one specific target can look like it
has learned something real about the image, when it may simply have
found a way to hit that target. We introduce \host{}, an audit that
combines held-out references, shuffled targets, and matched intervention
controls to tell these two possibilities apart. Applied to an
attention-plan captioner trained on MS-COCO, \host{} shows that most of
the apparent gain from picking the best of several optimised attempts
disappears once captions are scored against references the optimiser
never saw, an $11\times$ shrinkage in the headline gap. A further check,
inverting toward a caption taken from an unrelated image, reproduces a
comparably sized apparent gain under two of four scorings; the other two
show a smaller but real effect, so even that remainder cannot be called
purely image-specific. The underlying forward predictor shows no
established advantage over simply ignoring its attention plan. To
confirm the audit still catches a real, fixable problem, we engineer a
controlled fault and test two repairs: one using a privileged mask with
no reference access, and one using the same target-aware optimisation as
before. Both largely recover the lost performance; donor-image controls
confirm the recovery depends on the correct image, though it is not
driven entirely by matching the specific target used to steer it
either. We also audit three pretrained vision-language
models and find all of them push outputs close to a verbatim copy of an
unrelated caption once pushed hard enough, so one model's positive-looking score
is not meaningfully different from the other two's apparent failure:
both trace back to the same copying behaviour. Together, these findings
argue for reporting held-out transfer and verified recoverability
alongside raw oracle scores, rather than treating a good match to one
target as proof that real improvement is possible.
\end{abstract}

\section{Introduction}
\label{sec:intro}

Target-conditioned inversion freezes a model and optimises an internal
representation toward a reference output; we call such an optimised
representation, and by extension the scoring practice built on it, an
\emph{oracle}. Its score gap over a learned predictor can appear to measure
\emph{headroom}: the improvement an ordinary, image-only predictor could in
principle still obtain. However, the optimiser can exploit wording not
uniquely determined by the image; an expressive interface may fit almost
any target, a property we call \emph{selectivity} when it is instead
constrained to fit only image-appropriate content. Best-of-$k$ selection
further inflates the gap. Distinguishing these effects from
image-predictable improvement requires evaluating more than fit to the
optimisation target. We focus on the broader practice of interpreting
target-conditioned inversion gaps as predictive-headroom evidence,
rather than auditing one published claim; applying \host{} to existing
oracle-based estimates is a natural next step.

We organise the study around two questions: \emph{When does an oracle
overstate image-predictable improvement? Can an audit detect a known,
recoverable visual loss?} The first asks what remains after removing
target access and best-of-five selection from scoring. The second requires
a verified loss, not merely an intervention labelled as corruption.
We construct such a loss and test a reference-free, fault-aware repair:
it uses a privileged preprocessing mask, unavailable for unknown ordinary
prediction errors, rather than learning to discover them.

\begin{figure}[t]
\centering
\begin{tikzpicture}[font=\scriptsize,
  qbox/.style={draw=nSageLine,rounded corners=2pt,align=left,font=\normalsize,text width=0.9\linewidth,inner sep=3pt},
  rbox/.style={draw=nSageLine,rounded corners=1pt,align=left,text width=0.8\linewidth,inner sep=2.5pt},
  node distance=2mm and 0mm]
\node[qbox,fill=nSage] (c1q)
  {\textbf{(i) Held-out.} Does steering toward one reference move output
  toward \emph{other} valid descriptions?};
\node[rbox,draw=nSageLine,fill=nSageBg,below=2mm of c1q] (c1r)
  {\textit{Reject if:} no gain against refs.\ the optimiser never saw.};
\draw[-{Stealth[length=1.5mm]},thin,nInk] (c1q.south) -- (c1r.north);
\node[qbox,draw=nClayLine,fill=nClay,below=2mm of c1r] (c2q)
  {\textbf{(ii) Shuffled target.} Can the same procedure fit an
  \emph{unrelated} caption as well as the true one?};
\node[rbox,draw=nClayLine,fill=nClayBg,below=2mm of c2q] (c2r)
  {\textit{Reject if:} comparable fit to both -- generic steerability or
  copying.};
\draw[-{Stealth[length=1.5mm]},thin,nInk] (c2q.south) -- (c2r.north);
\node[qbox,draw=nSlateLine,fill=nSlate,below=2mm of c2r] (c3q)
  {\textbf{(iii) Matched control.} Does a dimension-matched, non-routing
  perturbation reproduce the effect?};
\node[rbox,draw=nSlateLine,fill=nSlateBg,below=2mm of c3q] (c3r)
  {\textit{Reject if:} equal parameter count alone, no matched effect.};
\draw[-{Stealth[length=1.5mm]},thin,nInk] (c3q.south) -- (c3r.north);
\end{tikzpicture}
\caption{\textbf{The \host{} protocol at a glance.} Three checks, applied
to any target-conditioned inversion; \cref{sec:protocol,sec:decision}
give exact definitions and verdict rules.}
\label{fig:summary}
\end{figure}
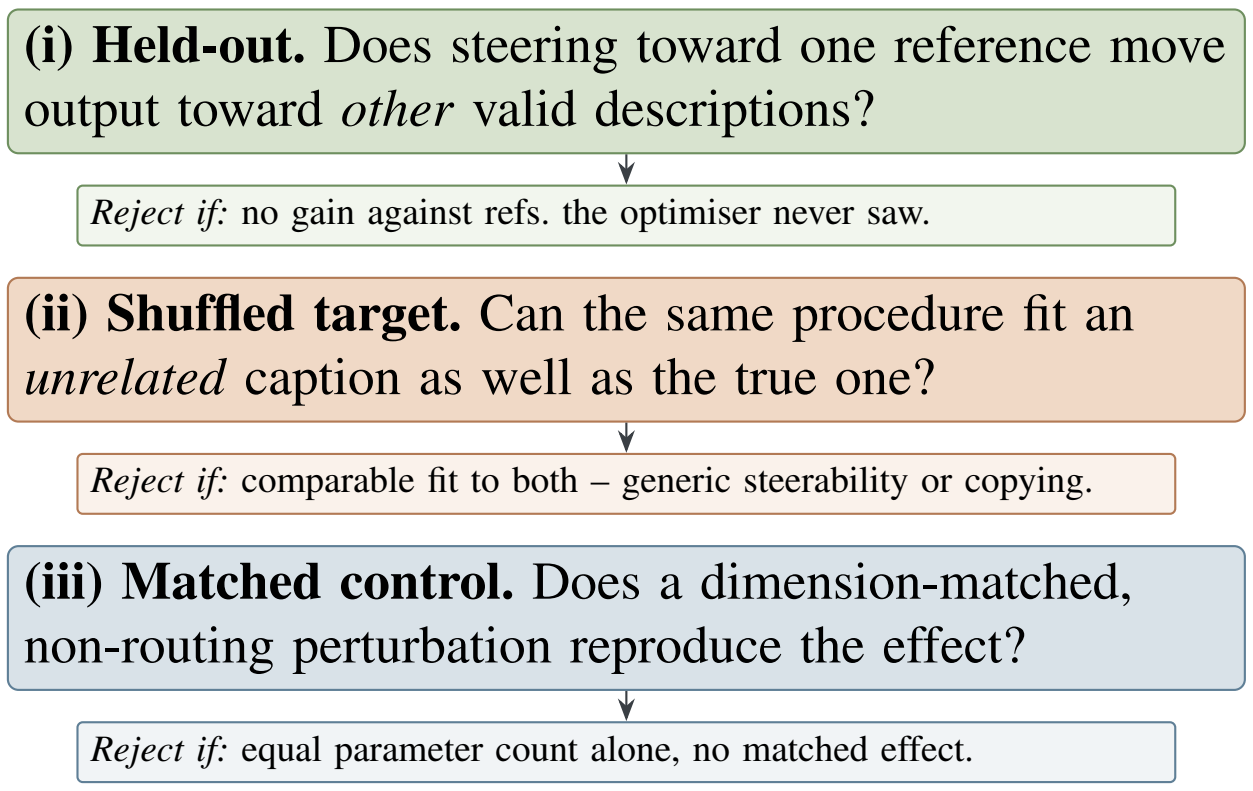

\paragraph{The \host{} protocol}
We propose three checks for any representation optimised by inversion
toward a target output (\cref{sec:protocol}), summarised in
\cref{fig:summary}. The shuffled-target check adapts control tasks for
probing~\cite{hewitt2019control}: rather than randomising labels for a
trained probe, we randomise targets for a per-example optimiser, testing
target leakage rather than probe capacity. We call this
held-out/shuffled-target (\host{}) scoring.

\paragraph{Findings and contributions}
Our contribution is the combination and adaptation of established controls
to audit target-conditioned representation inversion, not a new
representation-learning method or a universal theory of attention.
An explicit attention-plan captioner puts prediction, inversion, and
controls on the same frozen decoder interface (\cref{sec:method}). Across
three clean training seeds, the nominal oracle gain shrinks about
$11\times$ under held-out scoring (\cref{tab:decomp}), and a
reference-redundancy null shows the small remainder is not established
as image-specific under two of four scorings tested, though the other
two still show a smaller but real surviving effect
(\cref{sec:gapresults}). The constructed
visual fault then establishes recoverability and audit sensitivity where
random plan corruption does not: repair benefits depend on the correct
image's features (\cref{fig:visual_recovery,sec:visualcontrol}). Effect-matched
controls and secondary pretrained audits test steering, not architectural
causes (\cref{sec:dose,sec:blip2}).

\paragraph{Relevance} These checks are not unique to one captioner: any
large-model pipeline that reports a target-conditioned upper bound --
retrieval-augmented generation, LLM-judge scoring, large-scale captioning
or data-cleaning -- optimises toward a known reference at some stage. The
checks are designed to transfer to that setting; we test them here on one
6.2M-parameter captioner and a small number of pretrained models, not at
the scale such pipelines are usually evaluated at.

\section{Related Work}
\label{sec:related}

\paragraph{Attention, grounding, and interpretability}
Captioners with soft~\cite{xu2015show}, region-based~\cite{anderson2018bottom}
and Transformer~\cite{vaswani2017attention,cornia2020meshed} attention
route visual evidence; grounded description
methods~\cite{zhou2019gvd,mavroudi2022gvdcvae} supervise word--region
alignments or treat the alignment as a latent. TAB~\cite{rahmanzadehgervi2025tab}
inserts an editable attention bottleneck replaceable with ground-truth
attention for debugging change captions -- a localisation intervention,
not a target-conditioned inversion or a published headroom claim, and we
do not describe it as an oracle. A separate line of work debates whether
attention weights faithfully explain model
behaviour~\cite{jain2019attention,wiegreffe2019attention,abnar2020quantifying}.
Rather than interpreting attention read off a model, we audit the general
inversion-as-headroom practice over our own explicit interface. In
machine translation, hard-coded Gaussian attention~\cite{you2020hard} and
fixed encoder self-attention~\cite{raganato2020fixed} replace native
attention; our uniform-plan control instead removes only an external
bias, retaining learned $QK$ attention.

\paragraph{Controllable generation and representation steering}
Prompt-to-Prompt~\cite{hertz2022prompt} edits cross-attention in
text-to-image generation; hidden-state~\cite{subramani2022steering,li2023iti}
and embedding~\cite{lester2021prompt} perturbations steer frozen language
models. Target fit demonstrates controllability, not grounding; we
compare unrelated targets and match realised effects rather than treat
equal parameter counts as equal intervention strength.

\paragraph{Oracle and upper-bound evaluation}
Control tasks in representation probing randomise labels to separate
information from probe capacity~\cite{hewitt2019control}; \host{} adapts
this to per-example inversion, combining randomised targets, held-out
references and matched effects. Representation inversion as an instrument
dates to~\cite{mahendran2015inverting}; Show-and-Fool~\cite{chen2018showandfool}
already shows captioners can be steered toward adversarial targets, the
generic-steering failure mode our shuffled-target check isolates rather
than treats as novel. Makelov et al.~\cite{makelov2023illusion} document
illusory effects from subspace activation patching, motivating our
matched, dimension-controlled comparison over an uncontrolled one;
ROAR~\cite{hooker2019roar} bears on our uniform-plan and random-corruption
controls, which likewise remove information at test time rather than
retrain around it. Inversion here is an evaluation instrument; we do not
establish the prevalence of these confounds in published systems.

\section{Attention Plans as an Explicit Interface}
\label{sec:method}

\begin{figure*}[t]
\centering
\begin{adjustbox}{max width=\textwidth}
\begin{tikzpicture}[font=\small,>=Stealth,
  box/.style={draw=nSlateLine,rounded corners=3pt,align=center,minimum height=9mm,text width=28mm,fill=nSlate},
  ebox/.style={draw=nClayLine,rounded corners=3pt,align=center,minimum height=10mm,text width=24mm,fill=nSand,dashed},
  sbox/.style={draw=nSageLine,rounded corners=3pt,align=center,minimum height=10mm,text width=29mm,fill=nSage},
  cbox/.style={draw=nClayLine,rounded corners=3pt,align=center,minimum height=10mm,text width=29mm,fill=nClay},
  lbl/.style={font=\scriptsize\itshape,text=nInk,fill=white,inner sep=1pt},
  node distance=6mm and 8mm]
\node[box] (img) {Image\\(patch features $X$)};
\node[box,right=of img] (free) {Free captioner $f_\theta$\\(extract $A$)};
\node[box,right=of free] (den) {CFG denoiser\\$p_\phi(A\mid X)$};
\node[box,right=of den] (gdec) {Guided decoder\\$g_\psi(X,A)$, gain $\sigma(\gamma)$};
\node[box,right=of gdec] (cap) {Caption};
\node[ebox,below=26mm of den] (inv) {Target-aware inversion (on $A$)\\or hidden-state intervention};
\coordinate (heldx) at ($(img)!0.5!(free)$);
\node[sbox] (held) at (heldx |- inv) {Check (i): held-out refs\\image-predictable gain?};
\node[cbox,below=26mm of gdec,xshift=12mm] (shuffle) {Checks (ii)--(iii): shuffled target,\\dimension-matched control};
\draw[->] (img)--(free); \draw[->] (free)--node[above,lbl]{$A$}(den);
\draw[->] (den)--node[above,lbl]{$\hat A$}(gdec); \draw[->] (gdec)--(cap);
\draw[->,dashed,line width=0.7pt,nInk]
  ($(inv.north)+(-0.6,0)$) -- ++(0,1.5) -| node[pos=0.5,above,lbl]{$A^{*}$ to decoder} (gdec.south);
\draw[->,dashed,line width=0.7pt,nInk]
  (cap.south) -- ++(0,-0.35) -| node[pos=0.55,above,lbl]{target $y^{*}$} ($(inv.north)+(0.6,0)$);
\draw[->,dashed,line width=0.7pt,nInk]
  (cap.south) -- ++(0,-2.1) -| node[pos=0.5,above,lbl]{(for check i)} (held.north);
\draw[->,dashed,line width=0.7pt,nInk]
  (inv.west) -- node[pos=0.5,above,lbl]{$A^{*}/y^{*}$} (held.east);
\draw[->,dashed,line width=0.7pt,nInk]
  (inv.east) -- (shuffle.west);
\end{tikzpicture}
\end{adjustbox}
\caption{\textbf{Attention-plan interface and the \host{} checks.} Solid
arrows are the forward pass; dashed arrows are evaluation-time only, box
colour marking which check. Inversion returns $A^{*}$ to the decoder and,
with target $y^{*}$, feeds both \textbf{sage} (check i: does the caption
move toward other valid descriptions?) and \textbf{clay} (checks ii--iii:
can $A^{*}$ instead be pushed toward an unrelated caption, against a
non-routing control?), defined in \cref{sec:protocol}. The unbounded
control (\cref{sec:dose}) retains each learned gate $\sigma(\gamma)$.}
\label{fig:pipeline}
\end{figure*}
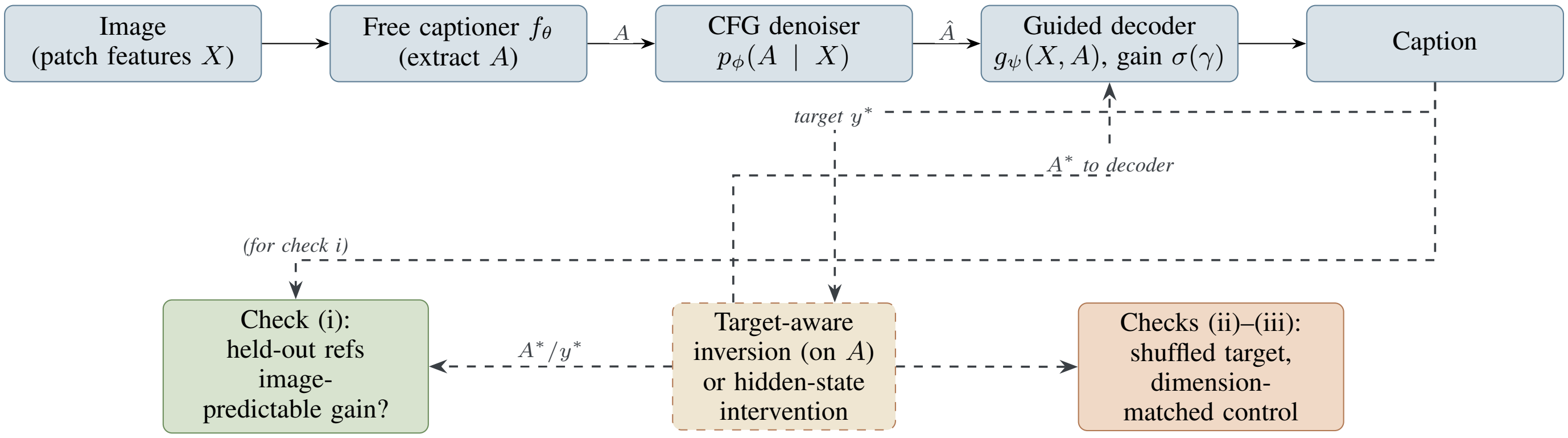

\paragraph{Plans}
The free captioner $f_\theta$ is a three-layer Transformer ($D{=}256$, four
heads, 6.2M parameters) over $N{=}256$ DINOv2~\cite{oquab2023dinov2} patch
features. Its plan is the last-layer cross-attention averaged over heads, one
row per output position: $A\in(\Delta^{N})^{L}$, $L{=}40$. Captions are
truncated or padded to $L$; step $l$ reads row $l$. Only rows consumed by
the caption affect its loss; the hidden-state control matches the nominal
$40\times256$ dimensions.

\paragraph{Forward predictor}
The denoiser $p_\phi$ combines message passing over patch features with
self-attention over rows (659K parameters), trained on 65{,}000 plans
(13{,}000 training images, five captions each). Validation images never
enter training at any stage. A random fraction
$r\sim U(0.1,0.95)$ of rows is
masked; for each masked row the denoiser predicts the index of the most
attended patch under cross-entropy, reconstructing a sequence of patch
indices rather than full distributions (\cref{sec:limits}). For
classifier-free guidance~\cite{ho2022classifier} patch features are
replaced by a learned null token with probability $0.15$, and guidance is
applied to logits,
\begin{equation}
  \hat\ell = \ell_\varnothing + s\,(\ell_X-\ell_\varnothing),\qquad
  \hat A = \mathrm{softmax}(\hat\ell),\quad s{=}2,
  \label{eq:cfg}
\end{equation}
keeping $\hat A$ on the simplex. MaskGIT-style~\cite{chang2022maskgit}
decoding fixes the $\lceil L/K\rceil$ most confident rows per step as one-hot
($K{=}4$), related to iterative denoising~\cite{austin2021structured,ho2020denoising}.
A KL salience term (weight $0.05$) favours distinctive patches; training
details and other $K$ values are in the supplement.

\paragraph{Guided decoder and channel gain}
$g_\psi$ matches $f_\theta$ except for single-head cross-attention whose logits
receive the plan through a learnable gate,
\begin{equation}
  \mathrm{Attn}=\mathrm{softmax}\Big(\tfrac{QK^\top}{\sqrt D}+\sigma(\gamma)\log\max(P,10^{-6})\Big)V,
  \label{eq:gate}
\end{equation}
with $P=\mathrm{softmax}(\tau A)$ for extracted/discrete plans, $\tau{=}10$,
so a one-hot row peaks at $0.989$; free inversion directly optimises
$P=\mathrm{softmax}(\ell)$. The elementwise floor bounds the implemented
log-plan span. The gate is initialised at
$\sigma(-2)\approx0.12$. Training mixes extracted and denoised plans equally,
with a KL-alignment term and $\mathcal L_{\mathrm{sal}}$. The selected
checkpoints' layer-0--2 gates are $(0.0759,0.0823,0.3714)$,
$(0.0930,0.1065,0.3699)$, and $(0.0877,0.0922,0.3561)$ for training
seeds 42, 7, and 13, respectively.
For a uniform external plan, $\log P$ is constant across patches and
cancels inside the softmax: learned $QK^\top$ attention remains active,
so this control removes only the external plan bias, not native
attention or routing -- a small gap or high selectivity may instead
reflect a decoder that discounts the interface; \cref{sec:dose} tests
intervention strength and bounds.

\paragraph{Plan inversion}
Given $X$ and target $y^{*}$ we solve
\begin{equation}
  A^{*}=\arg\min_{A\in(\Delta^N)^L}\;-\log g_\psi(y^{*}\mid X,A)
  \label{eq:inversion}
\end{equation}
with 300 Adam steps at learning rate $0.05$ from the denoised plan, and decode
greedily. Three parameterisations each expose $L\times N=10{,}240$ variables.
\emph{Free}: $A=\mathrm{softmax}(\ell)$, any patch distribution per row.
\emph{On-manifold}: one-hot patch indices consumed as
$\mathrm{softmax}(\tau\,\mathrm{onehot})$ and optimised with straight-through
gradients, restricting search to the predictor's discrete support, not
establishing a global discrete optimum.
\emph{Hidden-state control}: the plan stays at the denoised plan and we
optimise an additive bias on the decoder's $40\times256$ input states, the
same dimensionality acting outside the routing path.

\section{Measuring the Prediction Gap}
\label{sec:gap}

\paragraph{Data and metrics}
We use a subset of 15{,}000 MS-COCO~\cite{lin2014mscoco} images, each with
five references. Our primary experiment uses three independently trained seeds
(42, 7, 13), with the same disjoint 13{,}000 training, 1{,}000 validation,
and 1{,}000 test images at \emph{all three stages}: free captioner,
denoiser, and guided decoder. The 6{,}000-token vocabulary uses training
captions only. Each stage selects its checkpoint by minimum validation
loss. Stable-KL avoids softmax-underflow failures while retaining the
salience objective, except for a log-only dtype-tiny floor in the guided
term, a numerical modification at the underflow boundary rather than
exact equivalence there (details and finite-value checks in the supplement).
Earlier runs used test text for vocabulary and later-stage validation
images for training; they are ancillary, never pooled with clean results.

Primary ROUGE-1~\cite{lin2004rouge} is \texttt{rouge\_score} unigram
multiset F1 without stemming, with lowercase alphanumeric normalisation.
We additionally rescore saved captions with BERTScore~\cite{zhang2020bertscore}:
RoBERTa-large layer 17, raw F1, no IDF or baseline rescaling, using the
same reference slots and aggregation. Clean CIDEr-D~\cite{vedantam2015cider}
(fixed IDF) uses \texttt{pycocoevalcap}'s standard clipped 1--4-gram scoring,
Gaussian length penalty ($\sigma=6$), and raw scale, averaging reference
similarities rather than taking their maximum. Document frequencies are
estimated \emph{once} from 1{,}000 image documents, each containing five
references, and reused across all protocols, seeds, and bootstrap draws,
not refitted on inversion-job corpora. Excluded target slots enter only
these fixed scoring statistics, not held-out similarity or model selection.
As a correctness check, each of the three seeds' three primary metrics
(nine score vectors in total) was independently verified to match the
standard scoring library's output exactly before any aggregation.
Primary results average aligned
per-image scores equally across the three seeds \emph{before} paired
image-level bootstrap resampling ($10^4$ resamples, RNG seed 0, 95\%
percentile CIs). These intervals condition on three fixed trained models,
not 3{,}000 independent images, and exclude training-seed and selection
uncertainty. Running text rounds to four decimals, the precision our
intervals support; tables keep the full precision used to build those
intervals, which varies by metric (four decimals for ROUGE-1, five for
BERTScore, six for CIDEr-D) because each metric's differences live at a
different native scale, so a reader can recompute a reported difference
exactly rather than from already-rounded inputs. Per-seed estimates and descriptive
ranges are in the supplement; ranges are not CIs. Historical scale and pretrained-model
checks retain their saved CIDEr-D corpus statistics and raw scale unless
marked otherwise in the supplement, where that scale convention applies;
no value in this paper's main text uses it. Their absolute levels are not
directly comparable to the clean fixed-IDF scores here. Legacy
set-intersection ROUGE-1 remains archived, not relabelled as standard.

\paragraph{Test-image exposure} The clean pipeline's 1{,}000 test images
never enter training or vocabulary construction, and no design choice
reported as clean -- denoiser architecture, decoder gate, inversion
steps/learning rate, or $K_a$ -- was selected after observing a test
outcome; selection used only validation images (\cref{sec:visualcontrol}).
One exception is out of scope: earlier, ancillary runs used test text for
vocabulary and later-stage validation images for training; these are
never pooled with clean results, and no clean-pipeline choice was revised
in response to them.

\paragraph{Interpretation} Held-out scores measure transfer to other
descriptions, not a formal headroom bound or factual accuracy. BERTScore
adds contextual text similarity but does not test image grounding; its
raw scores have a high similarity floor. Reference-conditioned gains do
not automatically imply gains recoverable by an image-only predictor.
We separately report a reference-based absent-object proxy, not official
annotation-based CHAIR~\cite{rohrbach2018chair}.

\subsection{The \host{} protocol}
\label{sec:protocol}
For each test image with references $\mathcal R=\{r_1,\dots,r_5\}$ we invert
once toward each $r_k$, giving $\hat y_k$ (5{,}000 inversions per seed and
variant), and once toward a caption $m$ of another image under a fixed
random pairing (1{,}000 inversions per seed and variant). The denoised-plan
caption $\hat y_0$ is the baseline. The multi-reference maxima below apply
to ROUGE-1 and BERTScore; CIDEr-D instead averages reference similarities
over exactly the same eligible slots, with IDF fixed as above.
\begin{itemize}\setlength\itemsep{0pt}
\item \textbf{Single reference:} $S(\hat y_k,r_k)$ vs.\ $S(\hat y_0,r_k)$. The
inversion has seen what it is scored against; this row is reported only to
calibrate how effective inversion is.
\item \textbf{Held-out references (check i):}
$\max_{j\ne k}S(\hat y_k,r_j)$ vs.\ the same quantity for
$\hat y_0$. Does steering toward one valid description move the output toward
the \emph{other} valid descriptions of the same image?
\item \textbf{Shuffled target (check ii):} $S(\hat y_m,m)$ against chance
agreement $S(\hat y_0,m)$ measures how far the output can be pushed toward
another image's content; $\max_{r\in\mathcal R}S(\hat y_m,r)$ measures
retained own-image reference agreement, a grounding proxy.
\item \textbf{Matched control (check iii):} repeat with a non-routing
perturbation of identical dimensionality and optimiser; additionally
calibrate stopping steps on validation data and report test effect-size
residuals (\cref{sec:visualcontrol,sec:dose}), not causal equivalence.
\end{itemize}
Scores are not clipped at the baseline except where labelled;
\cref{tab:decomp} reports the clipped variant only to show its
contribution. Best-of-five means $\max_k S(\hat y_k,r_k)$, not the
maximum over all 25 pairs; clipping uses $\max_j S(\hat y_0,r_j)$ per
image. The human reference point, $\max_{j\ne k}S(r_k,r_j)$
(reference-averaged for CIDEr-D), is directly comparable to check (i);
exclusion is by slot, so duplicate captions elsewhere remain eligible.
Oracle, baseline, and human use identical reference slots; dimension
matching alone does not match realised effects (\cref{sec:dose}).

\subsection{Practical interpretation}
\label{sec:decision}
\host{} is a diagnostic protocol, not a validated headroom estimator or
a binary acceptance test. Interpret the checks jointly:
\begin{itemize}
\item \textbf{Reject this oracle as headroom evidence:} large own-target
fit with held-out loss, or near-verbatim fit to \emph{both} the true and
a shuffled target (the copying caveat; here, descriptively, single/seen
fit $\gtrsim0.95$ on these metrics' $0$--$1$ scale, covering every case
labelled this way below, not a validated universal cutoff) -- rejects the
evidential claim, not
the existence of headroom. Under near-total copying, check (i) reduces to
inter-reference agreement minus the baseline, so a nominally positive
held-out score reflects only where the baseline sat relative to that
agreement, not transfer; this takes priority over the comparable-fit
pattern below, which assumes the target fit itself is informative.
\item \textbf{Mixed evidence:} positive held-out transfer with comparable
true- and shuffled-target fit, \emph{short of near-total copying},
demonstrates generic steering alongside transfer. Do not automatically
reject real headroom; test repair or a learned predictor without
test-reference access, declaring its information.
\item \textbf{Support a bounded claim:} robust positive held-out gains
across references, metrics, and seeds, together with verified reference-free
repair or image-only learned-predictor gains, support recoverability under
the declared information available to repair, not a formal ceiling.
A privileged fault mask supports a constructed positive control, not
ordinary predictor headroom. Verify the deficit on validation data; score
repair and inversion against the same baseline and held-out slots, accounting
for matching residuals and uncertainty.
\item \textbf{Inconclusive:} incomplete reference coverage, limited
optimisation, native attention or gates bypassing the interface, sparse
events, a positive gain whose own reference-redundancy null is untested
or comparably sized, or imprecise confidence intervals can leave the
claim unresolved. Check coverage, search, interface exposure, or the
null, or collect more evidence; nonsignificance does not establish no
effect or equivalence.
\end{itemize}
Report effects and uncertainty, not universal cutoffs or acceptance rates.
\Cref{sec:visualcontrol} supports the bounded claim with fault-aware repair;
\cref{sec:corruption} remains a negative control: it did not establish a
recoverable deficit, which is itself informative about where the audit's
sensitivity does and does not extend. \Cref{tab:verdict} assigns each
primary clean-pipeline experiment to one outcome explicitly.

\begin{table}[t]
\centering
\caption{\textbf{Verdict assignment} for each primary clean-pipeline check
(\cref{sec:decision}'s four outcomes), stated explicitly rather than left
implicit. Full numbers are in the cross-referenced tables, not repeated
here.}
\label{tab:verdict}
\scriptsize
\setlength{\tabcolsep}{3pt}
\begin{tabular}{p{0.3\linewidth}p{0.6\linewidth}}
\toprule
Check & Verdict \\
\midrule
Free-plan oracle (\cref{tab:decomp,tab:protocol}) &
Inconclusive, metric-dependent: redundancy-null CI excludes zero for
content-word and CIDEr-D, includes zero for ROUGE-1 and BERTScore
(\cref{tab:nullfour}). No repair/predictor check on this undamaged
predictor either. \\
On-manifold oracle (\cref{tab:protocol}) & Inconclusive: smaller gain
than free plan; its own redundancy null reproduces a comparable gain
(CI includes zero). \\
Hidden-state control (\cref{tab:protocol}) & Reject as headroom evidence
from step $\approx$10 onward, once copying saturates; briefly ahead of
free plan at steps 1--5 (\cref{sec:dose}). \\
Visual fault, fault-aware repair (\cref{tab:visualcontrol,fig:visual_recovery}) &
Support a bounded claim: positive held-out gain, verified
image-dependent by donor-feature swap. \\
Visual fault, free-plan inversion (\cref{tab:visualcontrol}) &
Support a bounded claim: gain collapses on donor features, zero on
all-mean -- same standard as repair. \\
Random-plan corruption (\cref{sec:corruption}) & Inconclusive:
nonsignificant restoration does not establish no recoverable deficit. \\
Pretrained-model audits, BLIP-2 / InstructBLIP / Qwen2.5-VL
(\cref{sec:blip2}) & Reject for all three: BLIP-2/InstructBLIP via large
fit with held-out loss; Qwen via the copying caveat -- its apparent gain
is the other two's losses, sign flipped. \\
\bottomrule
\end{tabular}
\end{table}

\begin{table}[t]
\centering
\caption{\textbf{Where the free-plan nominal gap comes from} (clean
three-seed mean, $n{=}1000$, ROUGE-1). Each row removes one oracle
advantage, baseline scored \emph{the same way}. ``All refs'' averages
each inversion's best reference score; ``held-out'' excludes its target.}
\label{tab:decomp}
\small
\setlength{\tabcolsep}{3pt}
\begin{tabular}{lccc}
\toprule
Scoring & Oracle & Baseline & Gap \\
\midrule
Best 5, clipped & 0.6639 & 0.5494 & $+0.1145$ \\
Best 5, unclipped & 0.6535 & 0.5494 & $+0.1041$ \\
All refs, avg. & 0.5799 & 0.5494 & $+0.0305$ \\
Held-out & 0.5418 & 0.5313 & $+0.0105$ \\
\bottomrule
\end{tabular}
\end{table}

\begin{table*}[t]
\centering
\caption{\textbf{\host{} protocol}, clean three-seed mean, $n{=}1000$
(5{,}000 true-target, 1{,}000 shuffled-target inversions per seed/variant).
Oracle score (paired diff.\ from denoised-plan baseline); next line gives
its 95\% CI. All interfaces expose 10{,}240 variables; human held-out
agreement is ROUGE-1 $0.5133$/BERTScore $0.9290$ vs.\ baselines
$0.5313$/$0.9262$; fixed-IDF CIDEr-D baseline $0.9345$.}
\label{tab:protocol}
\small
\setlength{\tabcolsep}{4pt}
\begin{tabular*}{\textwidth}{@{\extracolsep{\fill}}llccc}
\toprule
Protocol & Metric & Free plan & On-manifold plan & Hidden-state control \\
\midrule
Single (target seen) & ROUGE-1 & 0.4442 \;($+0.0536$) & 0.3988 \;($+0.0082$) & 0.9742 \;($+0.5836$) \\
 & 95\% CI & [0.0503, 0.0570] & [0.0068, 0.0097] & [0.5775, 0.5898] \\
\textbf{Held-out (check i)} & ROUGE-1 & 0.5418 \;($+0.0105$) & 0.5342 \;($+0.0029$) & 0.5097 \;($-0.0216$) \\
 & 95\% CI & [0.0073, 0.0138] & [0.0012, 0.0046] & [$-$0.0291, $-$0.0140] \\
\textbf{Held-out (check i)} & BERTScore & 0.92727 \;($+0.00105$) & 0.92639 \;($+0.00017$) & 0.92246 \;($-0.00377$) \\
 & 95\% CI & [0.00050, 0.00161] & [$-$0.00014, 0.00048] & [$-$0.00499, $-$0.00252] \\
\textbf{Held-out (check i)} & CIDEr-D (fixed IDF) & 0.980212 \;($+0.045722$) & 0.944486 \;($+0.009996$) & 0.934378 \;($-0.000112$) \\
 & 95\% CI & [0.030923, 0.060852] & [0.002792, 0.017440] & [$-$0.035978, 0.036495] \\
\textbf{Shuffled: target fit} & ROUGE-1 & 0.2188 \;($+0.0108$) & 0.2094 \;($+0.0014$) & 0.9715 \;($+0.7635$) \\
 & 95\% CI & [0.0083, 0.0134] & [0.00004, 0.00276] & [0.7571, 0.7699] \\
\textbf{Shuffled: own refs} & ROUGE-1 & 0.5461 \;($-0.0033$) & 0.5493 \;($-0.0001$) & 0.2555 \;($-0.2938$) \\
 & 95\% CI & [$-$0.0069, 0.0004] & [$-$0.0021, 0.0020] & [$-$0.3030, $-$0.2847] \\
\bottomrule
\end{tabular*}
\end{table*}

\paragraph{A worked example}
Test image 0 (first by index, not selected for outcome) has references
including ``A man wearing a jacket, tie and holding a drink.'' Its
denoised-plan baseline, ``a man with a red tie is looking at a glass of
wine.'', scores ROUGE-1 $0.545$ against the other four. Free-plan
inversion toward the first reference gives ``a man wearing a tie and tie
is sitting on a couch.'', scoring identically: the wording moved but the
held-out score did not. Inverting toward an unrelated caption (``Two
young men jumping to grab a white Frizbee on a grassy field.'')
reproduces the baseline almost verbatim, again $0.545$: no generic
steering occurred either. We report this case deliberately, not because
exact-zero movement is itself common -- it is not: only $57.5\%$ of test
images move positively and $42.4\%$ negatively
(\cref{sec:gapresults}), leaving a small remainder, like this one, at
exactly zero -- but because its small magnitude of change is far more
representative of the overall distribution than a cherry-picked dramatic
example would be.

\subsection{Results}
\label{sec:gapresults}

\Cref{tab:decomp} decomposes the nominal $+0.1145$ free-plan gap.
Clipping at the baseline contributes $0.0104$; the largest component is
taking the best of five target-specific inversions. Scoring against a set
containing the inversion target adds another advantage. Held-out scoring
leaves $+0.0105$ [0.0073, 0.0138] ROUGE-1 (image-level CI), a
$10.9\times$ reduction; only $57.5\%$ of test images show any positive
held-out movement at all, with $42.4\%$ negative. The separate single-reference gain falls from
$+0.0536$ to $+0.0105$, about $5.1\times$. The per-seed held-out gains
are $+0.0120$, $+0.0075$, $+0.0121$ (seeds 42, 7, 13); treating these
three as the unit of replication, a seed-level $t$-interval ($\mathrm{df}{=}2$)
gives $[0.0040, 0.0170]$, positive but wide, alongside the tighter
image-level interval above. Neither interval alone reflects both sources
of uncertainty; they are not independent image replications.

\paragraph{A reference-redundancy null} A set of five
references to one image shares content, so steering toward one can raise
overlap with the others without any new use of the image. We estimate
this directly: for each test image, we take its already-computed
shuffled-target job (free-plan inversion toward an unrelated image's
reference) and score that output against the \emph{other four references
of the unrelated image}, with no possible image-specific grounding since
the inversion never saw that image. This null reproduces a gain of
$+0.0087$ [$0.0061,0.0112$], not reliably smaller than the real
held-out gain of $+0.0105$ above; the paired real-minus-null
difference is $+0.0018$ [$-0.0022,0.0058$], including zero. Under
unstemmed ROUGE-1, the primary held-out gain is thus not established as
exceeding generic caption-template overlap, though the positive point
estimate keeps it short of a pure-artifact claim too.

Unstemmed ROUGE-1 is dominated by function words, so we repeated the
null under content-word F1 (stopwords removed), fixed-IDF CIDEr-D, and
BERTScore, all with the same frozen-corpus scoring as elsewhere.
\begin{table}[h]
\centering
\caption{Reference-redundancy null across four scorings.}
\label{tab:nullfour}
\scriptsize
\setlength{\tabcolsep}{2pt}
\begin{tabular}{lccc}
\toprule
Metric & Real & Null & Diff [95\% CI] \\
\midrule
ROUGE-1 & $+0.0105$ & $+0.0087$ & $+0.0018$ [$-0.0022,0.0058$] \\
Content-word & $+0.0155$ & $+0.0065$ & $+0.0090$ [$0.0039,0.0140$] \\
CIDEr-D & $+0.0457$ & $+0.0047$ & $+0.0410$ [$0.0253,0.0562$] \\
BERTScore & $+0.0010$ & $+0.0006$ & $+0.0005$ [$-0.0001,0.0011$] \\
\bottomrule
\end{tabular}
\end{table}
The pattern splits two and two along how much each metric downweights
generic, frequent content: content-word F1 removes stopwords and
CIDEr-D uses fixed inverse-document-frequency weighting, while plain
ROUGE-1 and our raw, non-IDF-rescaled BERTScore do not. This grouping is
observed after the fact, not a mechanism we predicted in advance, so we
report all four rather than choose the favourable half. Mean caption
length is unchanged between the baseline
and true-target inversions ($10.2453$ versus $10.2459$ words), ruling out
a length confound.

The same null, applied to the constructed visual fault's free-plan
inversion (\cref{sec:visualcontrol}), behaves very differently: the real
held-out gain is $+0.0586$ [$0.0542,0.0632$] while the null is
$-0.0004$ [$-0.0035,0.0026$], essentially zero, and the paired
difference is $+0.0590$ [$0.0537,0.0645$], excluding zero by a wide
margin. Unlike the primary (undamaged) decomposition, the fault setting's
gain is not explained by generic overlap at all under this scoring (we
have not repeated this particular null under the other three) --
consistent with a real, substantial, recoverable visual deficit rather
than a small, confound-prone effect.

On-manifold inversion has a smaller positive held-out lexical gain
($+0.0029$ [$0.0012,0.0046$]), with its own reference-redundancy
null at $+0.0020$ [$0.0005,0.0034$] and a paired difference of
$+0.0009$ [$-0.0013,0.0031$] that also includes zero -- the same
inconclusive pattern as the free plan, not a stronger result -- whereas
the hidden-state control loses held-out ROUGE-1 agreement despite
near verbatim target fit (\cref{tab:protocol}). Fixed-IDF CIDEr-D likewise
attenuates free-plan gain, from $+0.5322$ against the seen target to
$+0.0457$ held-out; on-manifold held-out gain is positive, while the
hidden-state change is inconclusive rather than a clear loss.

A human reference scored against the other four reaches ROUGE-1
$0.5133$, versus baseline $0.5313$. This is a reference point, not a
ceiling or a claim of human-level quality. The target-aware gap includes
knowledge of \emph{which valid caption to produce}; it does not isolate
errors in the image-conditioned predictor or show that optimised soft
plans are recoverable by its discrete output interface.

\paragraph{Semantic transfer} Held-out BERTScore gains
(\cref{tab:protocol}) show the same ordering as ROUGE-1: free-plan's gain
is small but positive, not a null result; on-manifold is not significant;
hidden-state loses agreement despite near-verbatim fit. Per-seed free-plan
gains are $+0.0009$, $+0.0007$, $+0.0015$ (seeds
42, 7, 13); the seed-level $t$-interval, $[-0.00004,0.00213]$, includes
zero even though all three are individually positive -- we report both
intervals rather than the tighter one alone. Positive reference-conditioned
similarity does not itself demonstrate factual grounding or
image-predictable headroom; the shuffled and corruption checks test
different failure modes.

\subsection{Controls that do not use inversion}
\label{sec:converge}
An inversion estimate depends on its optimiser, so we separately compare
the clean forward predictor with a \textbf{uniform external plan}.
Denoised and uniform captions reach ROUGE-1 $0.5494$ and $0.5514$;
denoised-minus-uniform is $-0.0021$ [$-0.0048,0.0006$]. BERTScore
is $0.9285$ versus $0.9281$, a difference of $+0.0004$
[$-0.0001,0.0008$]. Neither establishes an advantage for the
predictor, nor equivalence. Native learned $QK$ attention remains active
under the uniform external plan. Historical extracted-plan, predictor
scaling, payload, and remedy sweeps are ancillary archives in the
supplement, not clean-run evidence that every better predictor would fail.

\subsection{A constructed visual-headroom control}
\label{sec:visualcontrol}
\begin{figure}[t]
\centering
\includegraphics[height=5.8cm]{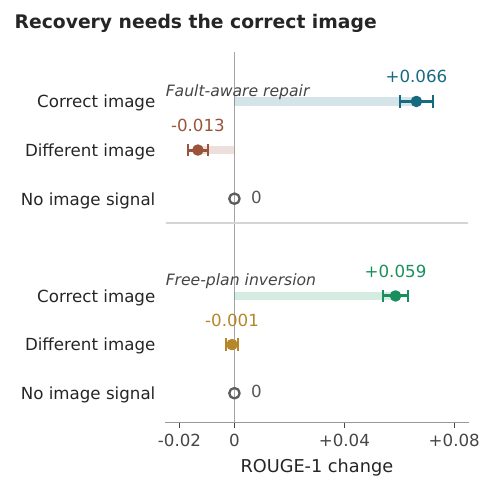}
\captionsetup{font=footnotesize}
\caption{\textbf{Recovery depends on the correct image, for both repair
and inversion.} Top: fault-aware repair, scored against all five
references. Bottom: the same donor/all-mean check for free-plan
inversion's own held-out gain (\cref{tab:visualcontrol}) -- a different
protocol, not comparable in scale to the top. ``Different image''
substitutes donor features (real evidence of dependence); ``no image
signal'' forces identical outputs by construction (hollow marker, no CI)
-- a sanity check, not evidence. Bars are paired image-bootstrap 95\% CIs,
1{,}000 images, three fixed models.}
\label{fig:visual_recovery}
\end{figure}

We retain the same frozen decoder, learned gates, and $L{=}40$, $N{=}256$
plan interface, but engineer a feature-space fault. An image-specific,
reference-blind random mask retains $K_a$ projected DINOv2 patch vectors
(anchors); other vectors become the global projected mean from the
13{,}000 training images. Each fault-plan row assigns $2\times10^{-6}$
to each anchor and distributes the remaining mass uniformly over the
background. Fault-aware repair reverses these roles using the privileged
preprocessing mask: zero optimisation steps, no training or reference
access. This mask is unavailable for unknown ordinary prediction errors;
the repair is not a learned discovery method. The fault is engineered in
feature space, not photographic corruption or an ordinary predictor deficit.

Before test evaluation, a local lock (a parameter choice fixed on
validation data and frozen before any test image is scored) selects
$K_a{=}16$ from the fixed grid $\{4,16,64\}$ on the first 200 validation
images by greatest eligible
five-reference repair gain. Eligibility requires mean ROUGE-1 gain
$\ge0.02$, positive lower CI bounds for repair-minus-fault and
own-minus-cyclic reference agreement, and finite, nonempty outputs.
These are control-construction criteria,
not universal \host{} thresholds. The first 150 validation images select
the hidden-state step closest to free inversion's mean target gain,
selecting step 2 in every seed. Matching overlaps anchor-count selection
and model-validation data; it is not independent calibration. All three
seeds then use all 1{,}000 test images, five true targets and one shuffled
target each, with no test selection. Inversion uses the same 300-step
Adam setup, starting from the fault plan (zero bias for hidden states).

\begin{table}[t]
\centering
\caption{\textbf{Constructed visual fault}, three-seed mean, 1{,}000
images. ROUGE-1 gains over the fault baseline, matched reference slots;
seen/held-out average five target jobs, shuffled scores agreement with
the unrelated target. Repair's shuffled entry is incidental agreement
(privileged mask, no target), not optimised fit.}
\label{tab:visualcontrol}
\small
\setlength{\tabcolsep}{3pt}
\begin{tabular}{lrrr}
\toprule
Intervention, steps & Seen & Held-out & Shuffled \\
\midrule
Free plan, 300 & $+0.06744$ & $+0.05862$ & $+0.00554$ \\
Hidden, 300 & $+0.67230$ & $+0.08620$ & $+0.75066$ \\
Hidden, val.\ 2 & $+0.06083$ & $+0.02908$ & $+0.02416$ \\
Fault-aware repair, 0 & $+0.05279$ & $+0.06508$ & $-0.00586$ \\
\bottomrule
\end{tabular}
\end{table}

\paragraph{Recoverability and transfer}
On identical held-out slots, free inversion and fault-aware repair both
show robust positive gains across all three metrics
(\cref{tab:recoverability}); repair's five-reference forward gain is
$+0.0662$ [$0.0604,0.0721$] over fault and $+0.0425$ over uniform.
\begin{table}[h]
\centering
\caption{\textbf{Recoverability across metrics}, identical held-out
slots, three-seed pooled, 1{,}000 images. Post-lock rescoring, same
scoring definitions as elsewhere; CIDEr-D uses fixed IDF.}
\label{tab:recoverability}
\scriptsize
\setlength{\tabcolsep}{3pt}
\begin{tabular}{lcc}
\toprule
Metric & Free inversion & Fault-aware repair \\
\midrule
ROUGE-1 & $+0.0586$ [$0.0542,0.0632$] & $+0.0651$ [$0.0596,0.0706$] \\
BERTScore & $+0.0107$ [$0.0099,0.0115$] & $+0.0120$ [$0.0111,0.0130$] \\
CIDEr-D & $+0.2568$ [$0.2370,0.2769$] & $+0.2787$ [$0.2560,0.3018$] \\
\bottomrule
\end{tabular}
\end{table}

\textbf{Absolute levels and recovered share.} Held-out ROUGE-1 on these
same 1{,}000 images, pooled over three seeds, is: intact (pre-fault)
$0.5313$; fault $0.4235$; repair $0.4886$; free inversion $0.4822$;
uniform external plan under the fault $0.4468$. Taking intact-minus-fault
($0.1078$) as the gap to close, repair recovers $60.4\%$ of it and free
inversion recovers $54.4\%$. Both gains are positive in every seed, but
free inversion remains significantly below repair: the paired
free-minus-repair held-out ROUGE-1 difference is $-0.0065$
[$-0.0096,-0.0034$], and both remain below the intact baseline --
recovery, not a new performance peak. All CIs bootstrap images after
averaging the three fixed seeds and exclude training-seed and selection
uncertainty.

\paragraph{Does free-plan inversion's own gain depend on the correct image}
We re-ran the same free-plan inversion job list with the decoder's image
features swapped to donor features (a fixed derangement of other test
images' features at the same retained anchor positions) and to
all-mean/null features (every position set to the global training mean;
\cref{fig:visual_recovery}, bottom). On donor features -- real, if wrong,
visual input -- the pooled held-out gain collapses to $-0.0009$
[$-0.0032,0.0014$], against $+0.0586$ [$0.0542,0.0632$] on the
correct image: this is the actual evidence that the gain depends on the
correct image. The all-mean condition is a sanity check, not further
evidence: with every position holding an identical value vector,
cross-attention output is mathematically invariant to the attention
weights applied to it, so the gain is forced to be exactly $0$ regardless
of what the audit would otherwise detect. By the donor standard, free-plan
inversion's $+0.0586$ held-out gain depends on the correct image the same
way repair's does.

\paragraph{Steering and visual provenance}
Hidden-state at 300 steps reaches the largest held-out gain in
\cref{tab:visualcontrol} ($+0.0862$), but by copying near-verbatim (seen
$0.9723$, shuffled $0.9715$). The copying caveat (\cref{sec:decision})
applies here too: its absolute held-out level,
$0.4235+0.0862=0.5097$, sits close to the intact human point ($0.5133$)
regardless of the fault baseline it started from, so this reflects
proximity to human agreement, not transfer -- the same signature as its
shuffled-target gain $+0.7507$ against an own-reference loss of
$0.1843$. Free inversion shows the opposite pattern: under shuffled
optimisation it still gains $+0.0299$ on own references, about half its
true-target held-out gain ($+0.0586$), so a substantial share of
free-plan recovery is target-agnostic rather than specifically
target-driven -- optimisation moving the plan away from the degenerate
fault regardless of which target it is given, without overturning the
donor-feature result below, which isolates the image-dependent component
directly. Two-step validation matching is imperfect: hidden-minus-free
true-target gain is $-0.0066$, with per-job mean absolute mismatch
$0.0885$. Recoverable visual loss, generic steering, and target-agnostic
drift thus coexist; \host{} is not a binary classifier of valid oracles.

A post-lock provenance diagnostic (\cref{fig:visual_recovery}) fixes
recipient masks and plans while substituting clean donor features at the
recipient's anchor positions (a fixed image derangement, not a
permutation of corrupted matrices). Against recipient references,
repair-minus-fault is $+0.0662$ with own
features but $-0.0133$ with donor features; the interaction is $+0.0795$
[$0.0730,0.0860$]. With all-mean features, fault and repair captions
are identical in every seed -- forced by construction, not further
evidence beyond the donor contrast above. On shared generated
fault-caption prefixes, last-layer attention mass on anchors rises from
$0.372\%$ to $69.05\%$. Native $QK$ remains active: anchors are
suppressed, not literally blocked. The donor swap establishes visual
recoverability with privileged fault information, not ordinary predictor
headroom or a ceiling.

\paragraph{A severity dose-response} The reported $K_a{=}16$
control is one severity, locked for greatest eligible repair gain, which
does not show the audit can detect a deficit of clean-run size. We ran
the same protocol, with no re-selection, at the other two points of the
fixed $\{4,16,64\}$ grid: $K_a{=}4$ (fewer retained anchors, more severe)
and $K_a{=}64$ (milder); and, as a post-hoc extension outside that
originally fixed grid, at $K_a\in\{128,192\}$ (very mild, near-intact),
marked $\dagger$ below.
\begin{table}[t]
\centering
\caption{\textbf{Fault-severity dose-response}, three-seed mean, held-out
ROUGE-1, $n{=}1000$. $K_a{=}16$ validation-locked; $K_a\in\{4,64\}$ same
protocol, no re-selection; $^\dagger$post-hoc extension beyond the
locked $\{4,16,64\}$ grid. Recovered share is gain over
(intact$-$fault); above $100\%$, free plan signals merged effects (see
text), repair signals noise near full recovery -- not over-recovery
either way.}
\label{tab:doseresponse}
\scriptsize
\setlength{\tabcolsep}{2.5pt}
\begin{tabular}{lccccc}
\toprule
$K_a$ & Fault & Rep.\ gain & Free gain & Rep.\ \% & Free \% \\
\midrule
4 (severe) & 0.3671 & $+0.0500$ & $+0.0418$ & $30.5$ & $25.4$ \\
16 (reported) & 0.4235 & $+0.0651$ & $+0.0586$ & $60.4$ & $54.4$ \\
64 (mild) & 0.4868 & $+0.0375$ & $+0.0403$ & $84.3$ & $90.6$ \\
128$^\dagger$ (very mild) & 0.5089 & $+0.0225$ & $+0.0298$ & $100.2$ & $132.7$ \\
192$^\dagger$ (near-intact) & 0.5184 & $+0.0132$ & $+0.0223$ & $101.9$ & $172.5$ \\
\bottomrule
\end{tabular}
\end{table}
Every gain's 95\% CI excludes zero at all five severities, so
recoverability does not collapse as the fault becomes milder or more
severe. Recovered share rises with $K_a$ through $K_a{=}64$ as expected,
but beyond it the free plan's share exceeds $100\%$ -- evidence the two
effects have merged, not over-recovery: free-plan inversion's gain over
the fault is no longer separable from its own intact-run held-out gain,
since both draw on the same small amount of real target information.
Even the mildest fault's free-plan gain-over-fault is still about
$2.1\times$ the clean held-out gain, so this extended grid gets closer
to, but still does not reach, clean-run size. Repair's recovered share,
by contrast, stays close to $100\%$ for $K_a\ge64$ (versus $30.5\%$ and
$60.4\%$ at $K_a{=}4$ and $16$), consistent with its privileged mask
rather than target information; its own slight excess there is the noise
described above, not a second merged-effect story, since repair never
has target access. Locating the exact failure point still needs a finer
severity knob, or a donor-feature/shuffled-target control at
$K_a\in\{128,192\}$, mirroring \cref{fig:visual_recovery}'s check at
$K_a{=}16$; neither is added here.

\subsection{Random-plan corruption: a negative control}
\label{sec:corruption}
The constructed fault should not be confused with ordinary plan
corruption. Replacing nested fractions $0,0.25,0.5,1$ of plan rows by
random patch choices, image features and gates unchanged, did not
establish a recoverable loss: across all three seeds and 1{,}000 images,
restoring the original plan at full corruption changes matched held-out
ROUGE-1 by $-0.0011$ [$-0.0038,0.0015$] (fixed-IDF CIDEr-D and an
exploratory BERTScore follow-up are also inconclusive). This does not
validate sensitivity to a defective ordinary predictor, consistent with
weak external-plan reliance; the complete sweep and follow-ups remain in
the supplement. The successful constructed control does not reverse this
negative result.

\section{Routing or Steering?}
\label{sec:channel}

A small gap could reflect an image constraint or a weak channel.
Shuffled and counterfactual targets test what an intervention can make the
model say, while effect matching tests how that behaviour depends on
intervention strength.

\subsection{Shuffled targets}
Inverting the clean free plan toward an unrelated image's caption raises
ROUGE-1 agreement from $0.2080$ (chance) to $0.2188$, while its own-image
agreement changes by $-0.0033$ [$-0.0069,0.0004$]. The hidden-state
bias, with the same dimensionality and optimiser budget, nearly reproduces
the unrelated caption ($0.9715$), losing $0.2938$ own-image agreement.
Free-plan own-image BERTScore also falls, by $0.0011$
[$-0.0017,-0.0004$]. Thus limited lexical deterioration is not
unchanged semantic quality. These comparisons concern the stated budget,
not maximum channel capacity or an isolated architectural cause.

\subsection{Counterfactual object injection}
We replace one reference object with a COCO object absent from that
image's references. A reference is eligible only if it contains a
single-word COCO-category mention with an absent replacement available;
99 of the 1{,}000 test images have no eligible reference (usually no
single-word category) and are dropped, leaving 901 jobs per seed, used
identically. Injection uses COCO synonym-category matching, no raw-word
fallback; absence in references is a proxy, not verified visual absence.
Free-plan injection counts are $1,4,1$ for seeds 42, 7, 13; at 300 steps,
hidden-state bias injects $893/901$ in each seed. All 32 bare fake-object
names are in the training vocabulary, eight punctuation-attached surface
forms are not; hidden injection is $893/893$ on representable cases and
$0/8$ on surface-OOV cases, so its failures do not indicate low injection
capability. The matched controls below test a different operating point.

\subsection{Selectivity and operating point}
\label{sec:dose}
Channel structure and realised effect size are distinct possible
contributors to selectivity. We choose a global hidden-state stopping
step on 150 unique validation features (indices 13000--13167, with
ineligible cases skipped), before evaluating all 901 test jobs. This
validation set is disjoint from test but also used for training-stage
checkpoint selection. On a fixed $0$--$20$-step grid, nearest mean target
ROUGE-1 gain selects step 2 in all seeds; nearest mean normalised token
Levenshtein distance from baseline selects step 3. Neither rule selects
on injection or individual test outcomes.

\Cref{tab:resolved} reports the clean results. Gain matching gives free
and hidden gains $+0.0476$ and $+0.0505$, a hidden-minus-free residual
$+0.0029$ [$-0.0016,0.0073$]. Edit matching gives distances
$0.3842$ and $0.3995$, residual $+0.0153$
[$0.0026,0.0274$]; hidden target gain exceeds free by $+0.0345$
[$0.0289,0.0401$]. Thus global matching is approximate and the edit
rule does not hold target gain fixed.

\paragraph{Held-out and own-reference outcomes at the matched steps}
Target gain and edit distance are not the outcomes this comparison exists
to inform. We additionally score the same three conditions, on the same
901 jobs, against each image's four unmodified references excluding the
swapped slot (held-out) and against all five (own-reference agreement),
added as two columns to \cref{tab:resolved}. At the gain-matched step, paired
hidden-minus-free differences include zero on both outcomes (held-out
$-0.0001$ [$-0.0043,0.0044$]; own-reference $+0.0032$
[$-0.0014,0.0079$]): this rule keeps both outcomes close, not just its
own target. At the edit-matched step, held-out again includes zero
($+0.0026$ [$-0.0022,0.0075$]), but own-reference agreement is
significantly higher for hidden than free ($+0.0229$
[$0.0173,0.0285$]): the edit rule is the weaker match on grounding as
well as on target gain.

Both matched controls have sparse injection. Mean rates are $0.222\%$
for free, $0.148\%$ for gain-matched hidden, and $0.185\%$ for edit-matched
hidden. Paired hidden-minus-free differences are $-0.074$ percentage
points (pp), CI $[-0.296,0.111]$, and $-0.037$pp,
CI $[-0.259,0.148]$, respectively. Counts are primary: these discrete
bootstrap intervals condition on the three models and validation-selected
steps, exclude selection uncertainty, and do not establish equivalence
or zero event risk. The historical per-image matching
and gate sweeps remain archived, not replicated clean findings.

\paragraph{A held-out-gain-vs-step curve} The matched-step comparison
above samples two specific steps (2 and 3); it does not show whether
``reject hidden-state as headroom evidence'' holds across the
optimisation budget or is an artefact of the particular steps compared.
We ran both parameterisations' held-out ROUGE-1 gain at steps
$\{0,1,2,3,5,10,20,50,100,150,200,300\}$ within single 300-step
trajectories, on 300 test images (first 300 by index, not selected on
outcome), three seeds; the full curve is in the supplement. The story is
neither ``indistinguishable at matched budget'' nor ``hidden-state always
worse'': at steps 1--5, hidden-state's held-out gain is briefly,
significantly \emph{higher} than free-plan's. Own-reference agreement
saturates toward near-total copying from step 10 onward ($+0.317$ at
step 10, a $+0.4152$ plateau by step 20); held-out gain for hidden-state
crosses zero already at step 10 ($-0.0162$ [$-0.0279,-0.0044$]) and
settles into a stable negative plateau ($\approx-0.030$ from step 20
onward), while free-plan's gain
stays flat near zero through step $\approx20$ then rises modestly to
$+0.008$--$+0.010$ by step 100. ``Reject as headroom evidence'' for
hidden-state is therefore robust from step 10 through 300, not merely at
300 -- the \cref{tab:resolved} matched-step comparison (steps 2--3)
instead sits inside the narrow transitional window where hidden-state is
briefly ahead.

\begin{table}[t]
\centering
\caption{\textbf{Validation-calibrated effect matching}, 901 test images
per seed. Gain is target ROUGE-1 minus baseline; edit is normalised token
Levenshtein distance; held-out/own-ref are the same metric scored
against four/five unmodified references. Means average seeds; injection
counts are per seed (42/7/13) out of 901; no per-image test selection.}
\label{tab:resolved}
\scriptsize
\setlength{\tabcolsep}{2.5pt}
\begin{tabular}{lccccc}
\toprule
Intervention / rule & Gain & Edit & Held-out & Own-ref & Inj. \\
\midrule
Free plan (300 steps) & $+0.0476$ & 0.3842 & $+0.0082$ & $+0.0268$ & 1/4/1 \\
Hidden, gain (2 steps) & $+0.0505$ & 0.3048 & $+0.0081$ & $+0.0300$ & 0/4/0 \\
Hidden, edit (3 steps) & $+0.0821$ & 0.3995 & $+0.0108$ & $+0.0497$ & 0/5/0 \\
\bottomrule
\end{tabular}
\end{table}

\paragraph{Unbounded bias on our architecture}
On 200 fixed images per clean seed (two true references, one shuffled
target each), we optimise an unconstrained $U\in\mathbb R^{40\times256}$
shared across all three layers, adding $\sigma(\gamma_l)U$ to the native
logits, matching the bounded arm's gates, variables, steps, and learning
rate. Bounded and unbounded target gains are $+0.0594$ and $+0.1310$;
held-out gains are $+0.0078$ [$-0.0009,0.0164$] and $+0.0116$
[$-0.0001,0.0233$], both including zero; shuffled-target gains remain
limited ($+0.0116$, $+0.0307$). Removing the log-plan bound does not
produce arbitrary copying at this budget, nor prove an architectural
cause for the contrast with pretrained models -- without the floor,
log-softmax differs from unconstrained logits only by a row constant,
testing the implemented bound, not simplex normalisation generally. A
reciprocal, effect-matched BLIP-2 experiment remains a natural next step.

\section{Secondary Pretrained-Model Audits}
\label{sec:blip2}

These portability checks use heterogeneous interfaces, training histories,
and budgets, not architectural causal comparisons. Full standard-metric
BLIP-2 tables and all model setups appear in the supplement's
\emph{Historical and pretrained-model studies} section.
On 500 COCO images with two true targets and one shuffled target each,
BLIP-2~\cite{li2023blip2} tests a full-rank Q-Former attention bias, a
rank-2 bias, and a query-embedding offset against native attention
(variable counts in the supplement). Reference-free learned rank-8
image-dependent and constant controls have held-out changes $-0.0081$
[$-0.0194,0.0032$] and $-0.0024$ [$-0.0097,0.0050$]: neither establishes
improvement or equivalence.

The full-rank bias nearly reproduces unrelated captions
($0.1947\!\to\!0.9632$), with 79\% mentioning a reference-absent object;
rank-2 and query-offset also show substantial shuffled fit. Inverting
toward one reference \emph{lowers} agreement with the other four
($0.6169\to0.5056$, change $-0.1113$ [$-0.1250,-0.0980$]), close to
single-annotator agreement $0.5121$; CIDEr-D falls similarly
($1.364\to0.923$, human $0.968$). This human point is not a ceiling or
evidence against all image-predictable improvement.

On 300 COCO images, InstructBLIP's~\cite{dai2023instructblip} full
attention bias and query offset reach seen-target fit $0.9828$/$0.9566$
and shuffled-target fit $0.9107$/$0.8793$ -- strong, though the query
variant falls short of our $0.95$ mark. Held-out agreement falls to
$0.5188$/$0.5005$ from a baseline ($0.6321$) that itself sits above this
cohort's human point ($0.5120$); own-image agreement after shuffled
optimisation drops to $0.2965$/$0.2612$, with 77.3\%/74.3\%
shuffled-caption hallucination.

On 150 images, Qwen2.5-VL-7B's~\cite{bai2025qwen25vl} image-token
attention bias and residual control both reach $1.0000$ on true and
shuffled targets (gains $+0.6571$, $+0.8338$), reduce shuffled-output
own-image agreement by $0.2104$, hallucinate at 79.3\%. Unlike
BLIP-2/InstructBLIP, this has a \emph{positive held-out gain}, $+0.0566$
[$0.0322,0.0809$] ($0.4565\to0.5131$), close to this cohort's human point
($0.5204$) because outputs reproduce targets.

\paragraph{Copying not transfer} BLIP-2 and InstructBLIP are rejected the
simpler way: large seen-target fit alongside a clear held-out
\emph{loss}, independent of any copying threshold. Qwen needs the
copying caveat instead: its held-out score is a nominal \emph{gain}, but
near-verbatim fit to both targets means that gain reflects proximity to
this cohort's human point, not transfer -- the same artifact as the
other two's losses, sign flipped, though only Qwen's verdict turns on
it.

The attention biases here are unbounded, zero-initialised, and ungated.
Our gate-matched unbounded control does not reproduce the same copying
(\cref{sec:dose}); intervention strength and interface differences
remain possible explanations. All BLIP-2 results use the correct
generation start token.

\section{Limitations}
\label{sec:limits}

\textbf{Matching and sensitivity.} Calibration reuses model-validation
data; the visual control also overlaps anchor-count selection and effect
matching. Conditional intervals exclude selection uncertainty; residual
mismatches preclude causal equivalence. Fault-aware repair uses
privileged mask information, establishing sensitivity to a known fault,
not autonomous discovery of ordinary predictor errors. Random plan
corruption (\cref{sec:corruption}), an excluded non-finite training run
(unused), and the supplementary analytic toy do not establish positive
vision-model sensitivity.

\textbf{Data and architecture.} The primary pipeline has strict splits and
a training-only vocabulary, but three seeds do not characterise the
training distribution, and 300 inversion steps do not establish channel
capacity. Conclusions concern the tested predictors, including briefly
trained BLIP-2 rank-8 models. The custom captioner is a diagnostic interface,
not evidence of a beneficial plan predictor: its advantage over uniform
external plans is unresolved. BLIP-2 pretraining includes COCO. Full-COCO
forward runs (supplement) use training seeds 42 and 7, with
inversion/counterfactual tests on seed 42 only, unmatched, so not
clean-pipeline replications.

\textbf{Metrics and search.} Five references incompletely cover valid
descriptions; ROUGE-1, CIDEr-D, and BERTScore are reference-based
proxies, not factuality judgments. The donor-feature interaction
establishes image dependence, not factual correctness. The absent-object
proxy depends on reference coverage; content-word selectivity is not
frequency-matched and can miss synonyms. Discrete patch prediction and
one-initialisation search may understate gains from stronger predictors
or search. Lowercase vocabulary versus naturally-cased references may
explain the human BERTScore shortfall under case-sensitive scoring;
case-normalised rescoring would clarify this.

\textbf{Single-reference applicability.} Check (i) needs at least two
references per image to hold one out, so it cannot run unmodified where
LLM outputs are evaluated against one reference. Checks (ii)--(iii) need
only one and transfer directly. A single-reference check (i) needs a
different held-out construction, e.g.\ an independent second response.

Several directions follow: applying \host{} to published headroom
estimates, better-matched pretrained-model interventions, and
single-reference held-out checks.

\section{Conclusion}
\host{} separates target fit, held-out transfer, and shuffled-target
steering. Across three clean seeds, the nominal ROUGE-1 gap shrinks
$10.9\times$ under held-out scoring; a reference-redundancy null shows
that, under two of four scorings, the small remainder is not established
as image-specific rather than generic template overlap, while the other
two still show a smaller but real surviving effect. A same-interface
constructed feature-space
fault supports positive held-out transfer and fault-aware repair across
metrics using a privileged mask, and both repair and free-plan inversion's
recovery are verified, by a donor-feature swap, to depend on the correct
image (\cref{sec:visualcontrol}); generic steering remains possible
throughout. Random plan corruption does not establish a recoverable
deficit, and the ordinary forward predictor still has no established
advantage over uniform with native attention retained. \host{} therefore
supports bounded, setting-specific claims through transfer, verified
recoverability, and validation-calibrated controls -- including null
checks against its own apparent positive results -- not a formal ceiling
or architectural cause.

\section*{Acknowledgment}
This research has been partially funded by the Lamarr Institute for
Machine Learning and Artificial Intelligence, which is funded by the
Federal Ministry of Research, Technology and Space (BMFTR) and the state
of North Rhine-Westphalia.

{\footnotesize
\bibliographystyle{IEEEtran}
\bibliography{references}

@inproceedings{chang2022maskgit,
  title={{MaskGIT}: Masked Generative Image Transformer},
  author={Chang, Huiwen and Zhang, Han and Jiang, Lu and Liu, Ce and Freeman, William T},
  booktitle={CVPR},
  year={2022}
}

@inproceedings{xu2015show,
  title={Show, attend and tell: Neural image caption generation with visual attention},
  author={Xu, Kelvin and Ba, Jimmy and Kiros, Ryan and Cho, Kyunghyun and Courville, Aaron and Salakhudinov, Ruslan and Zemel, Rich and Bengio, Yoshua},
  booktitle={ICML},
  year={2015}
}

@inproceedings{vaswani2017attention,
  title={Attention is all you need},
  author={Vaswani, Ashish and Shazeer, Noam and Parmar, Niki and Uszkoreit, Jakob and Jones, Llion and Gomez, Aidan N and Kaiser, {\L}ukasz and Polosukhin, Illia},
  booktitle={NeurIPS},
  year={2017}
}

@inproceedings{ho2020denoising,
  title={Denoising diffusion probabilistic models},
  author={Ho, Jonathan and Jain, Ajay and Abbeel, Pieter},
  booktitle={NeurIPS},
  year={2020}
}

@article{ho2022classifier,
  title={Classifier-free diffusion guidance},
  author={Ho, Jonathan and Salimans, Tim},
  journal={arXiv preprint arXiv:2207.12598},
  year={2022}
}

@inproceedings{hertz2022prompt,
  title={Prompt-to-prompt image editing with cross attention control},
  author={Hertz, Amir and Mokady, Ron and Tenenbaum, Jay and Aberman, Kfir and Pritch, Yael and Cohen-Or, Daniel},
  booktitle={ICLR},
  year={2023}
}

@inproceedings{lin2014mscoco,
  title={{Microsoft COCO}: Common objects in context},
  author={Lin, Tsung-Yi and Maire, Michael and Belongie, Serge and Hays, James and Perona, Pietro and Ramanan, Deva and Doll{\'a}r, Piotr and Zitnick, C Lawrence},
  booktitle={ECCV},
  year={2014}
}

@article{oquab2023dinov2,
  title={{DINOv2}: Learning robust visual features without supervision},
  author={Oquab, Maxime and Darcet, Timoth{\'e}e and Moutakanni, Th{\'e}o and Vo, Huy and Szafraniec, Marc and Khalidov, Vasil and Fernandez, Pierre and Haziza, Daniel and Massa, Francisco and El-Nouby, Alaaeldin and others},
  journal={TMLR},
  year={2024}
}

@inproceedings{anderson2018bottom,
  title={Bottom-up and top-down attention for image captioning and visual question answering},
  author={Anderson, Peter and He, Xiaodong and Buehler, Chris and Teney, Damien and Johnson, Mark and Gould, Stephen and Zhang, Lei},
  booktitle={CVPR},
  year={2018}
}

@inproceedings{lin2004rouge,
  title={{ROUGE}: A package for automatic evaluation of summaries},
  author={Lin, Chin-Yew},
  booktitle={ACL Workshop},
  year={2004}
}

@inproceedings{hewitt2019control,
  title={Designing and Interpreting Probes with Control Tasks},
  author={Hewitt, John and Liang, Percy},
  booktitle={Proceedings of EMNLP-IJCNLP},
  pages={2733--2743},
  year={2019}
}

@inproceedings{vedantam2015cider,
  title={{CIDEr}: Consensus-based image description evaluation},
  author={Vedantam, Ramakrishna and Lawrence Zitnick, C and Parikh, Devi},
  booktitle={CVPR},
  year={2015}
}

@inproceedings{austin2021structured,
  title={Structured denoising diffusion models in discrete state-spaces},
  author={Austin, Jacob and Johnson, Daniel D and Ho, Jonathan and Tarlow, Daniel and van den Berg, Rianne},
  booktitle={NeurIPS},
  year={2021}
}

@inproceedings{li2023blip2,
  title={{BLIP-2}: Bootstrapping Language-Image Pre-Training with Frozen Image Encoders and Large Language Models},
  author={Li, Junnan and Li, Dongxu and Savarese, Silvio and Hoi, Steven},
  booktitle={ICML},
  year={2023}
}

@inproceedings{cornia2020meshed,
  title={Meshed-Memory Transformer for Image Captioning},
  author={Cornia, Marcella and Stefanini, Matteo and Baraldi, Lorenzo and Cucchiara, Rita},
  booktitle={CVPR},
  year={2020}
}

@inproceedings{dai2023instructblip,
  title={{InstructBLIP}: Towards General-Purpose Vision-Language Models with Instruction Tuning},
  author={Dai, Wenliang and Li, Junnan and Li, Dongxu and Tiong, Anthony Meng Huat and Zhao, Junqi and Wang, Weisheng and Li, Boyang and Fung, Pascale and Hoi, Steven},
  booktitle={NeurIPS},
  year={2023}
}

@article{bai2025qwen25vl,
  title={{Qwen2.5-VL} Technical Report},
  author={Bai, Shuai and Chen, Keqin and Liu, Xuejing and Wang, Jialin and Ge, Wenbin and Song, Sibo and Dang, Kai and Wang, Peng and Wang, Shijie and Tang, Jun and others},
  journal={arXiv preprint arXiv:2502.13923},
  year={2025}
}

@inproceedings{mahendran2015inverting,
  title={Understanding Deep Image Representations by Inverting Them},
  author={Mahendran, Aravindh and Vedaldi, Andrea},
  booktitle={CVPR},
  year={2015}
}

@inproceedings{chen2018showandfool,
  title={Attacking Visual Language Grounding with Adversarial Examples: A Case Study on Neural Image Captioning},
  author={Chen, Hongge and Zhang, Huan and Chen, Pin-Yu and Yi, Jinfeng and Hsieh, Cho-Jui},
  booktitle={ACL},
  year={2018}
}

@article{makelov2023illusion,
  title={Is This the Subspace You Are Looking for? An Interpretability Illusion for Subspace Activation Patching},
  author={Makelov, Aleksandar and Lange, Georg and Nanda, Neel},
  journal={arXiv preprint arXiv:2311.17030},
  year={2023}
}

@inproceedings{hooker2019roar,
  title={A Benchmark for Interpretability Methods in Deep Neural Networks},
  author={Hooker, Sara and Erhan, Dumitru and Kindermans, Pieter-Jan and Kim, Been},
  booktitle={NeurIPS},
  year={2019}
}

@inproceedings{mavroudi2022gvdcvae,
  title     = {Weakly-Supervised Generation and Grounding of Visual Descriptions with Conditional Generative Models},
  author    = {Mavroudi, Effrosyni and Vidal, Ren{\'e}},
  booktitle = {Proceedings of the IEEE/CVF Conference on Computer Vision and Pattern Recognition (CVPR)},
  pages     = {15544--15554},
  year      = {2022}
}

@inproceedings{rahmanzadehgervi2025tab,
  title     = {{TAB}: Transformer Attention Bottlenecks Enable User Intervention and Debugging in Vision-Language Models},
  author    = {Rahmanzadehgervi, Pooyan and Nguyen, Hung Huy and Liu, Rosanne and Mai, Long and Nguyen, Anh Totti},
  booktitle = {Proceedings of the IEEE/CVF International Conference on Computer Vision (ICCV)},
  pages     = {22551--22562},
  year      = {2025}
}

@inproceedings{jain2019attention,
  title     = {Attention is not Explanation},
  author    = {Jain, Sarthak and Wallace, Byron C.},
  booktitle = {Proceedings of NAACL-HLT},
  pages     = {3543--3556},
  year      = {2019}
}

@inproceedings{wiegreffe2019attention,
  title     = {Attention is not not Explanation},
  author    = {Wiegreffe, Sarah and Pinter, Yuval},
  booktitle = {Proceedings of EMNLP-IJCNLP},
  pages     = {11--20},
  year      = {2019}
}

@inproceedings{zhou2019gvd,
  title     = {Grounded Video Description},
  author    = {Zhou, Luowei and Kalantidis, Yannis and Chen, Xinlei and Corso, Jason J. and Rohrbach, Marcus},
  booktitle = {Proceedings of the IEEE/CVF Conference on Computer Vision and Pattern Recognition (CVPR)},
  pages     = {6578--6587},
  year      = {2019}
}

@inproceedings{rohrbach2018chair,
  title     = {Object Hallucination in Image Captioning},
  author    = {Rohrbach, Anna and Hendricks, Lisa Anne and Burns, Kaylee and Darrell, Trevor and Saenko, Kate},
  booktitle = {Proceedings of EMNLP},
  pages     = {4035--4045},
  year      = {2018}
}

@inproceedings{subramani2022steering,
  title     = {Extracting Latent Steering Vectors from Pretrained Language Models},
  author    = {Subramani, Nishant and Suresh, Nivedita and Peters, Matthew E.},
  booktitle = {Findings of the Association for Computational Linguistics: ACL 2022},
  pages     = {566--581},
  year      = {2022}
}

@inproceedings{li2023iti,
  title     = {Inference-Time Intervention: Eliciting Truthful Answers from a Language Model},
  author    = {Li, Kenneth and Patel, Oam and Vi{\'e}gas, Fernanda and Pfister, Hanspeter and Wattenberg, Martin},
  booktitle = {Advances in Neural Information Processing Systems (NeurIPS)},
  year      = {2023}
}

@inproceedings{lester2021prompt,
  title     = {The Power of Scale for Parameter-Efficient Prompt Tuning},
  author    = {Lester, Brian and Al-Rfou, Rami and Constant, Noah},
  booktitle = {Proceedings of EMNLP},
  pages     = {3045--3059},
  year      = {2021}
}

@inproceedings{abnar2020quantifying,
  title     = {Quantifying Attention Flow in Transformers},
  author    = {Abnar, Samira and Zuidema, Willem},
  booktitle = {Proceedings of ACL},
  pages     = {4190--4197},
  year      = {2020}
}

@inproceedings{you2020hard,
  title     = {Hard-Coded {Gaussian} Attention for Neural Machine Translation},
  author    = {You, Weiqiu and Sun, Simeng and Iyyer, Mohit},
  booktitle = {Proceedings of the 58th Annual Meeting of the Association for Computational Linguistics},
  publisher = {Association for Computational Linguistics},
  pages     = {7689--7700},
  year      = {2020},
  doi       = {10.18653/v1/2020.acl-main.687},
  url       = {https://aclanthology.org/2020.acl-main.687/}
}

@inproceedings{raganato2020fixed,
  title     = {Fixed Encoder Self-Attention Patterns in Transformer-Based Machine Translation},
  author    = {Raganato, Alessandro and Scherrer, Yves and Tiedemann, J{\"o}rg},
  booktitle = {Findings of the Association for Computational Linguistics: EMNLP 2020},
  publisher = {Association for Computational Linguistics},
  pages     = {556--568},
  year      = {2020},
  doi       = {10.18653/v1/2020.findings-emnlp.49},
  url       = {https://aclanthology.org/2020.findings-emnlp.49/}
}

@inproceedings{zhang2020bertscore,
  title     = {{BERTScore}: Evaluating Text Generation with {BERT}},
  author    = {Zhang, Tianyi and Kishore, Varsha and Wu, Felix and Weinberger, Kilian Q. and Artzi, Yoav},
  booktitle = {International Conference on Learning Representations},
  year      = {2020},
  url       = {https://openreview.net/forum?id=SkeHuCVFDr}
}
}

\end{document}